%% file: main.tex
\documentclass[10pt,twocolumn,letterpaper]{article}

\usepackage[pagenumbers]{cvpr} %

\usepackage[T1]{fontenc}


\definecolor{cvprblue}{rgb}{0.21,0.49,0.74}

\newcommand{\refrow}[1]{\textcolor{gray}{#1}}

\usepackage[pagebackref,breaklinks,colorlinks,allcolors=cvprblue]{hyperref}
\usepackage{times}
\usepackage{booktabs,xcolor,adjustbox,makecell}

\usepackage{booktabs}

\usepackage{siunitx}
\usepackage{algorithm,algorithmic,listings}
\makeatletter
\AtEndDocument{%
  \immediate\write\@auxout{\string\newlabel{main:nfig}{{\the\c@figure}{}{}{}{}}}%
  \immediate\write\@auxout{\string\newlabel{main:ntab}{{\the\c@table}{}{}{}{}}}%
  \immediate\write\@auxout{\string\newlabel{main:neq}{{\the\c@equation}{}{}{}{}}}%
}
\makeatother

\def\confName{CVPR}
\def\confYear{2027}

\title{Harnessing Frontier Models for Closed-Loop Driving}

\author{
Rodrigue de Schaetzen\thanks{Equal contribution. Corresponding authors:\protect\newline \texttt{\{rodrigue.schaetzen, adam.sigal\}@torc.ai}} $^{1,2,3}$ \quad
Adam Sigal\footnotemark[1] $^{1}$ \quad
Xingcheng Zhou$^{4}$ \\
Dmitriy Rivkin$^{1}$ \quad
Edoardo Palladin$^{1,5}$ \quad
Roger Girgis$^{1}$ \quad
Luke Rowe$^{2,3}$ \\
Liam Paull$^{2,3,6}$ \quad
Mario Bijelic$^{1,7}$ \quad
Felix Heide$^{1,7}$ \\[0.8em]
$^{1}$Torc Robotics \quad
$^{2}$Mila \quad
$^{3}$Université de Montréal \quad
$^{4}$Technical University of Munich   \\
$^{5}$Zuse Institute Berlin \quad
$^{6}$CIFAR AI Chair \quad
$^{7}$Princeton University \\[0.8em]
  \href{https://torc-ai.github.io/DriveTutor}{\texttt{torc-ai.github.io/DriveTutor}}
}

\begin{document}
\maketitle
\input{sec/0_abstract}    
\input{sec/1_intro}

\input{sec/2_related_work}

\input{sec/3_method}
\input{sec/4_implementation}
\input{sec/5_experiments}

\input{sec/6_conclusion}

{
    \small
    \bibliographystyle{ieeenat_fullname}
    \bibliography{main}
}

\end{document}

%% file: sec/0_abstract.tex
\begin{abstract}

Edge cases that induce driving policy failures in simulation can reveal what a policy needs to learn, but often do not provide the expert demonstrations needed to facilitate learning. Common approaches acquire these demonstrations either through reinforcement learning, which requires expensive per-scenario training, or human annotation, which is costly to scale. We instead propose to use the world knowledge and reasoning of frontier models to fill this gap: an agentic driving harness built on top of a multimodal foundation model which serves as a general-purpose solver for challenging scenarios that lack expert trajectories. Our framework, DriveTutor, equips a frontier model with generalized driving skills to reason about difficult situations and execute trajectories in closed-loop simulation. As frontier models are too costly to run onboard, we distill these trajectories and the agent's accompanying reasoning into a compact vision-language-action model that runs without the agent at inference.
The DriveTutor harness enables Claude Opus 5.5 to improve from 15.8\% to 65.3\% completion rate on a held-out subset of HUGSIM, and from 27.9 to 69.0 in HD-Score, when compared against a naive baseline harness.
Fine-tuning ReCogDrive on DriveTutor's expert trajectories and reasoning captions yields 51.2 HD-Score, versus 18.2 when fine-tuning on logged human driving.
DriveTutor thus offers a scalable path from identifying rare failures to generating the demonstrations needed to learn from them. We will publicly release all code and models to support further research.

\end{abstract}

%% file: sec/1_intro.tex
\section{Introduction}
\label{sec:intro}

The problem-solving capabilities of frontier AI models such as Claude Opus 5.5~\cite{anthropic2026opus55} and
GPT-6 Astra~\cite{openai2026gpt6astra} are improving rapidly, leading to advances in mathematical discovery~\cite{romeraparedes2024funsearch, georgiev2026mathematical},
scientific programming~\cite{aygun2026era}, and biomedical hypothesis
generation~\cite{coscientist}. These agents have also demonstrated the ability to collaborate and coordinate inside a swarm, independently exploring and jointly discovering reusable skills. For example, ASPIRE~\cite{lu2026aspire} repairs robotic control programs using execution feedback and retains validated fixes, while Voyager~\cite{wang2024voyager} builds a library of self-authored executable behaviors. In this work, we explore how these capabilities can be used in autonomous driving, a domain characterized by a long-tail distribution where robust behavior in rare events is critical, yet hard to learn from sparse real data.

Hand-crafted rules struggle to cover the diversity of long-tail events~\cite{zhang2021roach}. Recent reinforcement learning approaches~\cite{gigapixel,cusumanotowner2025robustautonomyemergesselfplay} seek to fill these gaps through large-scale self-play, \eg, Gigapixel trains a privileged teacher for 25 billion agent steps~\cite{gigapixel}. This large scale necessitates the use of highly efficient, simplistic simulators to achieve the required throughput. As such, it can capture diversity in agent-agent interactions but not diverse obstacles, agent types, lighting phenomena, weather, etc. 

Learned planners such as PlanT demonstrate how expert driving behavior can be transferred through
imitation~\cite{renz2023plant}, but even large driving datasets inevitably 
miss the failure and recovery maneuvers needed for robust learning~\cite{bansal2019chauffeurnet}. Furthermore, no dataset can cover the full spectrum of possibilities that may be encountered on the road.
Language-based reasoning in foundation models such as Alpamayo~\cite{nvidia2025alpamayo} offers a potential solution: the model may rely on the general world knowledge acquired during pretraining to determine the correct behavior in unseen driving situations. However, the failure and recovery gap still remains. For successful generalization in long-tail scenarios the model must be trained on many examples of complex reasoning, and scenarios where such reasoning is required are few in real driving.

Simulation can address the lack of complex situations at scale. ScenarioControl generates road layouts and traffic scenes from text or images~\cite{gao2026scenariocontrol}, while Ctrl-Crash produces controllable
crash videos~\cite{gosselin2025ctrlcrash}. At the behavioral level, CAT-K
improves the realism of closed-loop traffic
rollouts~\cite{zhang2025catk}, and CtRL-Sim generates reactive traffic agents
with controllable, including adversarial, behavior~\cite{rowe2025ctrlsim}. Benchmarks such as Longest6, Fail2Drive, and NavSafe-$\infty$~\cite{ltf, gerstenecker2026fail2drive, bao2026navsafe} provide challenging closed-loop tests, yet these simulated scenarios are rarely accompanied by expert trajectories with reasoning annotations.

We propose DriveTutor to bridge the expert trajectory gap. The DriveTutor harness allows a frontier model to perceive and act by providing a collection of skills learned from experience. The harness and skills are optimized in a collaborative self-improvement loop.
The agent uses the harness to drive through environments, generating expert trajectories with reasoning annotations. Distilling these demonstrations into a compact vision-language-action (VLA) policy transfers the resulting behavior to an efficient model.

\begin{figure*}[!htbp]
  \centering
  \includegraphics[width=0.95\linewidth]{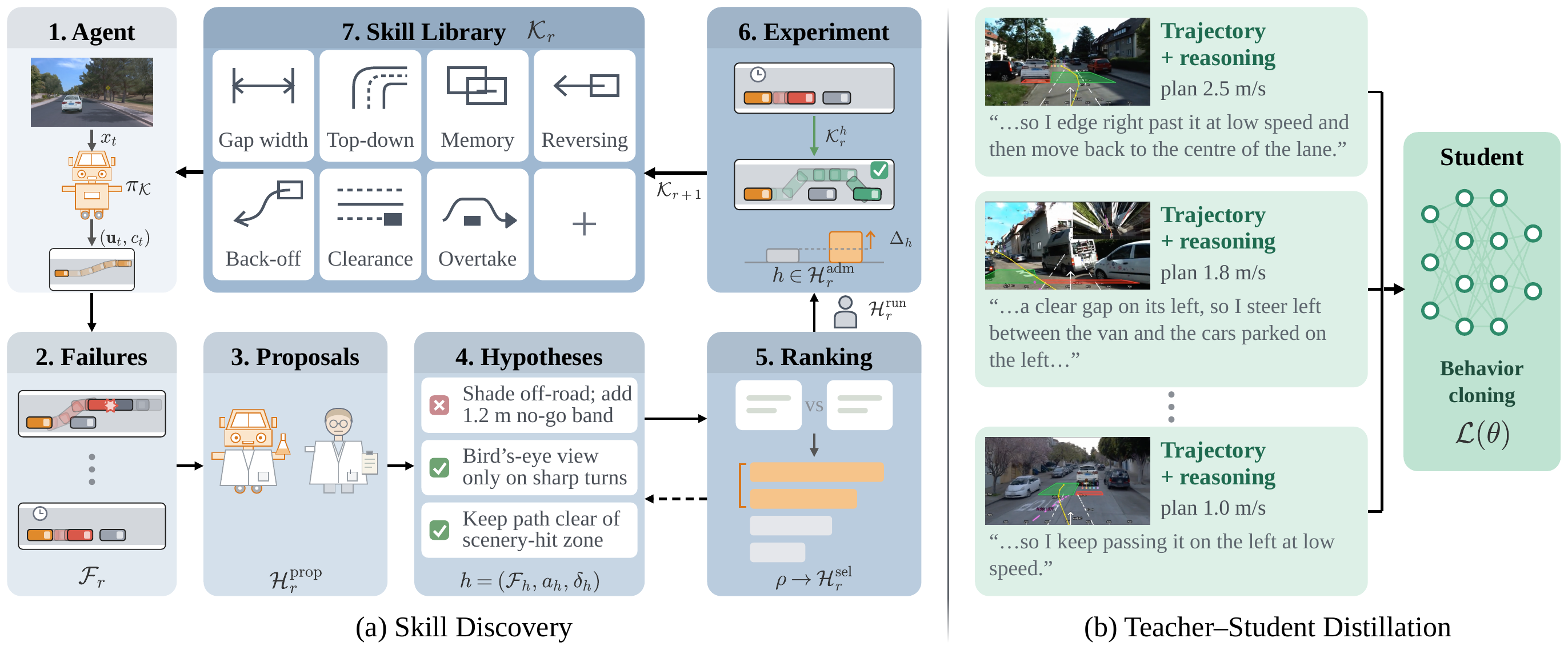}
  \vspace{-1eM}
  \caption{%
    \textbf{DriveTutor overview.}
    (\textit{a}) A frontier LLM drives in closed loop through a
    harness of reusable skills; a discovery agent grows the harness
    by proposing and validating new skills against observed failures.
    (\textit{b}) The teacher's executed trajectories and reasoning
    chains are distilled into a compact VLA student, removing the
    teacher and harness at inference.
  }
  \label{fig:system}
\end{figure*}

Our contributions are as follows:
\begin{itemize}
\item \emph{DriveTutor}, a driving teacher that equips a multimodal foundation model with skills discovered from its failures through agent-proposed, human-approved experiments, without requiring ground-truth expert trajectories.
\item Distillation of DriveTutor's trajectories and decision-time reasoning into a compact VLA student that runs without the agent or harness at inference.
\item Closed-loop results on HUGSIM and AlpaSim in which both teacher and student outperform comparable methods.
On HUGSIM, the teacher reaches 69.0 HD-Score and distillation raises the 2B student from 27.4 to 51.2.
On AlpaSim, teacher (68.3) and student (63.6) outperform the 10B and 34B Alpamayo models (57.2 and 54.1).
\item Ablations showing that each discovered skill improves closed-loop performance, together adding 41.1 HD-Score points over an actions-only harness.
The skills also transfer to three other base LLMs, including an open-weight model, adding 17 to 27 points each, and the teacher's reasoning traces add 10.0 points to the distilled student.
\end{itemize}

%% file: sec/2_related_work.tex
\section{Related work}

We organize related work into two fields: vision-language models trained for driving~\cite{emma,lmdrive,li2026recogdrive} and agentic harnesses that adapt frozen models through tools and feedback~\cite{mao2024languageagentautonomousdriving,jiang2024koma,ramabadran2026drivingbench,liu2026autoagent0agenticruntimesafe}.
The present work bridges these fields. DriveTutor is a harness of driving skills developed via agentic skill discovery. The expert trajectories and reasoning traces it generates are used to distill a smaller student model.
\paragraph{Vision-language models for driving.}
Early VLMs such as EMMA \cite{emma} generate trajectories as text,
while VLAs such as LMDrive \cite{lmdrive} predict continuous
waypoints. Many VLAs train on planning and auxiliary objectives such
as object detection, motion prediction, scene understanding, and
geometric reconstruction
\cite{emma,yao2026vlga,zhou2026qwendrive,
zhou2025opendrivevlaendtoendautonomousdriving,
cao2026evodrivevla,liu2026drivepi}.
End-to-end planning is generally the ultimate objective, with
auxiliary objectives providing additional supervision, positive
transfer, and improved observability.

Recent architectural developments include dedicated continuous-action
decoders, sometimes using diffusion-based trajectory generation
\cite{fu2025orion,li2026recogdrive,huang2026automot}, and explicit
or latent reasoning mechanisms
\cite{nvidia2025alpamayo,zheng2026drivema,luo2026lastvla,
wang2026lecdrive}.
The latter aim to improve planning through semantic, spatial, and
temporal reasoning, either generating intermediate language-based
decisions or learning structured latent representations.

Another direction integrates world modeling, predicting future
images, scene dynamics, or latent representations to inform planning
\cite{li2025drivevlaw0worldmodelsamplify,futuresightdrive,
yan2026wcogvla,jia2026driveworldvla,yu2026hyworldvla}.
Other approaches introduce persistent language-based memory
\cite{yan2026admemo} or location-specific adaptation of a frozen
VLA through learned prompts \cite{zhu2026clap}.
While many VLAs are trained primarily on offline demonstrations,
some incorporate reinforcement learning
\cite{fu2025minddrive,li2026recogdrive}, with closed-loop
performance also demonstrated by methods such as
SimLingo \cite{renz2025simlingo}.

These modestly sized VLAs attain impressive driving performance, but their general reasoning capabilities and world knowledge fall short of much larger frontier models.

\paragraph{Agent harnesses for driving.}
Frozen LLMs and VLMs can be adapted for driving and robotic tasks through context construction, memory, and tool use~\cite{wen2023dilu,mao2024languageagentautonomousdriving,jiang2024koma,ma2024lampilot}.
A \emph{harness} provides observation and action interfaces and manages prompts, memory, and execution feedback.
These interfaces support camera-based driving~\cite{jia2026bench2drivevl,ramabadran2026drivingbench} and agentic supervision of learned driving or navigation policies~\cite{liu2026autoagent0agenticruntimesafe,zhou2026navgpt3}.
Early language-model driving agents operated primarily on textual
scene representations, using tools, memory, and reflection to
inform decisions
\cite{wen2023dilu,mao2024languageagentautonomousdriving,
jiang2024koma}. Agent-Driver \cite{mao2024languageagentautonomousdriving} exposes perception and prediction
modules as callable tools, while DiLu~\cite{wen2023dilu} and KoMA~\cite{jiang2024koma} retrieve prior
experiences to guide planning; KoMA also explores shared memory
and multi-agent decision-making. LaMPilot instead uses an
off-the-shelf LLM to generate driving programs from predefined
action primitives \cite{ma2024lampilot}.

Multimodal harnesses use frozen VLMs to interpret camera observations and select actions for closed-loop driving and navigation~\cite{dong2024generalizing,mip,jia2026bench2drivevl}.
In indoor navigation, MIP \cite{mip} finds that strong frontier
models can navigate with minimal interfaces, while additional
waypoint tools can be more beneficial to weaker models.
Real-vehicle experiments range from LLM-based interpretation of
passenger requests in an existing driving stack
\cite{cui2024talk2drive}, to VLM guidance of a learned controller
on a small experimental vehicle \cite{dong2024generalizing},
to direct steering and speed control of a full-size car by
GPT-6 Astra at low speeds on a closed cone course in DrivingBench
\cite{ramabadran2026drivingbench}. Complementarily, AutoAgent0~\cite{liu2026autoagent0agenticruntimesafe} augments a compact frozen driving policy with trajectory verification and VLM-guided recovery. Lastly, NavGPT-3 \cite{zhou2026navgpt3}
explores embodied navigation and asynchronous
delegation between frontier reasoning models and trained action
policies. 
Our approach combines failure-driven discovery of reusable driving skills with distillation: the resulting teacher produces trajectories and explanations for training a compact driving policy that operates without the frontier model at inference.

%% file: sec/3_method.tex
\section{Method}
\label{sec:method}

We build DriveTutor by optimizing the skill library provided to a frozen multimodal foundation model (in our experiments, we use Claude Opus 5.5~\cite{anthropic2026opus55}) using closed-loop execution feedback.
At each iteration, failures are identified, and new hypotheses to address them are proposed. Those which are ranked most promising are then evaluated as skills.
Successful rollouts from the finalized teacher then provide supervision for a compact driving policy.

\subsection{Driving Teacher}
\label{sec:teacher}

Let $\mathcal{K}$ denote the teacher's set of driving skills, each implemented as a reusable tool or procedure.
At planning step $t$, the teacher receives context $x_t$, comprising sensor observations, ego state, and route information.
Conditioned on $\mathcal{K}$, it predicts a waypoint sequence $\mathbf{u}_t$ and a short textual reasoning caption $c_t$:
\begin{equation}
    (\mathbf{u}_t,c_t)=\pi_{\mathcal{K}}(x_t).
    \label{eq:teacher}
\end{equation}
Let $z$ denote a scenario and its rollout conditions, including a random seed where supported.
A controller specific to the environment executes successive plans from $\pi_{\mathcal{K}}$, producing the closed-loop rollout
\begin{equation}
    \tau_{\mathcal{K}}(z)=\operatorname{Rollout}(\pi_{\mathcal{K}},z).
    \label{eq:teacher-rollout}
\end{equation}
At each planning step $t$, the teacher receives updated observations and replans until the scenario terminates.
The teacher's model weights remain fixed; skill discovery changes only the skill set $\mathcal{K}$ available through its harness.

We score the executed rollout with $q(\tau)$, where larger values indicate better driving performance.
We optimize this skill set $\mathcal{K}$ to increase the mean score on a nonempty development set $\mathcal{Z}_{\mathrm{dev}}$:
\begin{equation}
    J(\mathcal{K};\mathcal{Z}_{\mathrm{dev}})
    =\frac{1}{|\mathcal{Z}_{\mathrm{dev}}|}
      \sum_{z\in\mathcal{Z}_{\mathrm{dev}}}q(\tau_{\mathcal{K}}(z)).
    \label{eq:discovery-objective}
\end{equation}
The search operates on discrete skill implementations and uses no gradients through the teacher or simulator.
Evaluation scenarios $\mathcal{Z}_{\mathrm{test}}$ are excluded from skill discovery.

\subsection{Failure-Driven Skill Optimization}
\label{sec:skill-discovery}

We adopt an approach for 
hypothesis generation, review, ranking, and evolution inspired by Co-Scientist~\cite{coscientist}, 
and execution-based repair and retention of reusable skills from ASPIRE~\cite{lu2026aspire}.
In our setting, each hypothesis links observed driving failures to a proposed change in the teacher's skill library.

\paragraph{Failure cases.}
At discovery iteration $r$, library $\mathcal{K}_r$ produces rollouts $\tau_r(z)=\tau_{\mathcal{K}_r}(z)$, from which we collect
\begin{equation}
\begin{aligned}
    \mathcal{F}_r=\bigl\{&(z,\tau_r(z),\sigma_r(z)):\\
                       &z\in\mathcal{Z}_{\mathrm{dev}},\ f(\tau_r(z))=1\bigr\}.
\end{aligned}
    \label{eq:failure-set}
\end{equation}
Here $f(\tau)\in\{0,1\}$ indicates failure, and $\sigma_r(z)$ summarizes the observed failure using rollout frames, action traces, and evaluation metrics.
Failures include collisions, departures from the drivable region, and insufficient progress (stalling).

\paragraph{Hypothesis.}
Given failures $\mathcal{F}_r$, the current library, and previous experiment reports, a set of hypotheses $\mathcal{H}_r^{\mathrm{prop}}$ is proposed.
Each hypothesis is represented by
\begin{equation}
    h=(\mathcal{F}_h,a_h,\delta_h),
    \qquad \varnothing\ne\mathcal{F}_h\subseteq\mathcal{F}_r,
    \label{eq:hypothesis}
\end{equation}
where $\mathcal{F}_h$ is the subset of failures of the class that $h$ targets, $a_h$ states the hypothesis' proposed cause and effect, and $\delta_h$ specifies a change to the skill library: an addition of a new skill or revision of an existing one.
A reviewer checks that the proposal addresses the recorded failures and can be tested by changing the library $\mathcal{K}$.
The hypotheses that pass review form $\mathcal{H}_r^{\mathrm{rev}}\subseteq\mathcal{H}_r^{\mathrm{prop}}$.

\paragraph{Ranking.}
We form the selected set $\mathcal{H}_r^{\mathrm{sel}}\subseteq\mathcal{H}_r^{\mathrm{rev}}$ from reviewed hypotheses using their Elo ratings $\rho$:
\begin{equation}
\begin{aligned}
\mathcal{H}_r^{\mathrm{sel}}={}&\operatorname{Top}_{B}(\mathcal{H}_r^{\mathrm{lead}};\rho)\\
        &\cup\operatorname{Top}_{\max(0,\,B-|\mathcal{H}_r^{\mathrm{lead}}|)}
         (\mathcal{H}_r^{\mathrm{rev}}\setminus\mathcal{H}_r^{\mathrm{lead}};\rho).
\end{aligned}
    \label{eq:hypothesis-selection}
\end{equation}
Here $\mathcal{H}_r^{\mathrm{lead}}\subseteq\mathcal{H}_r^{\mathrm{rev}}$ contains one highest-rated hypothesis per cluster, $B$ is the proposal budget, and $\operatorname{Top}_k$ selects up to $k$ hypotheses by rating.
Unclustered hypotheses form singleton clusters.

The ratings follow pairwise decisions $w_{ij}=\operatorname{Compare}(h_i,h_j)\in\{0,1\}$, where a ranking agent judges expected gain, testability, cost, required information, and regression risk based on the reviews and estimated failure probability.
The scheduler draws unplayed pairs from proposed, reviewed, or testing hypotheses, prioritizing shared clusters, fewer prior matches, higher combined ratings, and smaller rating gaps, with a per-round participation cap.
For a loss ($w_{ij}=0$) or win ($w_{ij}=1$) of $h_i$, we update
\begin{equation}
\begin{aligned}
    \hat{w}_{ij}&=\bigl(1+10^{(\rho_j-\rho_i)/\beta}\bigr)^{-1},\\
    \rho_i&\leftarrow\rho_i+\eta(w_{ij}-\hat{w}_{ij}),\\
    \rho_j&\leftarrow\rho_j-\eta(w_{ij}-\hat{w}_{ij}),
\end{aligned}
    \label{eq:hypothesis-ranking}
\end{equation}
where $\hat{w}_{ij}$ is the expected outcome for $h_i$, $\beta>0$ sets the rating scale, and $\eta>0$ the update size; both updates use pre-match ratings.
The rating determines experiment priority, and an agent creates new proposed hypotheses from highly ranked parents, their reviews, match rationales, and experiment reports; children record their parents and start with fresh ratings, while parents remain unchanged.

\paragraph{Experiments.}
For each hypothesis $h\in\mathcal{H}_r^{\mathrm{sel}}$ selected by ranking, we apply its skill change $\delta_h$ to construct the candidate library $\mathcal{K}_r^h=\operatorname{Apply}(\mathcal{K}_r,\delta_h)$, with rollouts $\tau_h(z)=\tau_{\mathcal{K}_r^h}(z)$.
The proposed experiment compares $\mathcal{K}_r^h$ with $\mathcal{K}_r$ on a scenario set $\mathcal{Z}_h\subseteq\mathcal{Z}_{\mathrm{dev}}$.
Write $\mathcal{Z}_h=\mathcal{Z}_h^{\mathrm{tgt}}\cup\mathcal{Z}_h^{\mathrm{ctl}}$, where $\mathcal{Z}_h^{\mathrm{tgt}}$ contains scenarios from the targeted failure classes and $\mathcal{Z}_h^{\mathrm{ctl}}$ is a control set.
The experiment proposal specifies both libraries, the scenarios, acceptance criteria, and estimated rollout cost.
A human reviews the proposals and approves a subset $\mathcal{H}_r^{\mathrm{run}}\subseteq\mathcal{H}_r^{\mathrm{sel}}$ for execution:
\begin{equation}
    \mathcal{E}_r
    =\{(h,\mathcal{K}_r,\mathcal{K}_r^h,\mathcal{Z}_h):
     h\in\mathcal{H}_r^{\mathrm{run}}\}.
    \label{eq:experiment-set}
\end{equation}
Both libraries are evaluated under the same conditions.
For each tested hypothesis, we measure the score
\begin{equation}
    \Delta_h
    =\frac{1}{|\mathcal{Z}_h|}\sum_{z\in\mathcal{Z}_h}
        \left[q(\tau_h(z))-q(\tau_r(z))\right].
    \label{eq:experiment-gain}
\end{equation}
\paragraph{Admission and update.}
Let $\mathcal{Z}_h^{\mathrm{obs}}\subseteq\mathcal{Z}_h$ contain scenarios with both outcomes recorded.
Recovered scenarios $\mathcal{Z}_h^{+}$ (a previous failure case on which the candidate succeeds) and regressions $\mathcal{Z}_h^{-}$ (a previous success on which the candidate now fails) are:
\begin{equation}
\begin{aligned}
    \mathcal{Z}_h^{+}&=\{z\in\mathcal{Z}_h^{\mathrm{obs}}:f(\tau_r(z))=1,\ f(\tau_h(z))=0\},\\
    \mathcal{Z}_h^{-}&=\{z\in\mathcal{Z}_h^{\mathrm{obs}}:f(\tau_r(z))=0,\ f(\tau_h(z))=1\}.\end{aligned}
    \label{eq:recovery-regression}
\end{equation}
Let $\mathcal{H}_r^{\mathrm{sup}}\subseteq\mathcal{H}_r^{\mathrm{run}}$ contain experimentally supported hypotheses whose changes are not redundant with the current library. A hypothesis is excluded if its recovered and regressed scenarios largely match those of a skill already in $\mathcal{K}_r$ (Jaccard similarity $\geq 0.8$). 
The admitted set is
\begin{equation}
\begin{aligned}
    \mathcal{H}_r^{\mathrm{adm}}=\bigl\{h\in\mathcal{H}_r^{\mathrm{sup}}:\;&
        \mathcal{Z}_h^{\mathrm{ctl}}\subseteq\mathcal{Z}_h^{\mathrm{obs}},\\
        &|\mathcal{Z}_h^{+}\cap\mathcal{Z}_h^{\mathrm{tgt}}|>
         |\mathcal{Z}_h^{-}\cap\mathcal{Z}_h^{\mathrm{tgt}}|,\\
        &\mathcal{Z}_h^{-}\cap\mathcal{Z}_h^{\mathrm{ctl}}=\varnothing\bigr\}.
\end{aligned}
    \label{eq:skill-admission}
\end{equation}
For a jointly validated combination of changes from $\mathcal{H}_r^{\mathrm{adm}}$, let $\mathcal{K}_r^+$ contain new or revised skills and $\mathcal{K}_r^-$ the skills they replace.
We update
\begin{equation}
    \mathcal{K}_{r+1}
      =(\mathcal{K}_r\setminus\mathcal{K}_r^-)\cup\mathcal{K}_r^+.
    \label{eq:skill-update}
\end{equation}
If no change passes validation, both sets are empty and $\mathcal{K}_{r+1}=\mathcal{K}_r$.
Experiment reports and review summaries inform the next iteration, which continues until the search budget is exhausted or no further experiments are selected.
The final library is frozen before held-out evaluation.

\subsection{Teacher Distillation}
\label{sec:distillation}

The teacher with final library $\mathcal{K}_\star$ generates expert demonstrations in the simulated environment.
Accepted rollouts supply a dataset of trajectory segments $\mathcal{D}_{\mathrm{teach}}=\{(\tilde{x}_t,\mathbf{y}_t,c_t)\}$, where $\tilde{x}_t$ contains the inputs available to the student at deployment, $\mathbf{y}_t$ is a future segment of the executed ego trajectory, and $c_t$ is the teacher's accompanying explanation.
The trajectory target is aligned to the student's prediction horizon and coordinate frame.
A student with parameters $\theta$ predicts a trajectory $\hat{\mathbf{y}}_\theta(\tilde{x})$ and, if supported, a distribution $p_\theta(c\mid\tilde{x})$ over explanations.
Its supervised objective is
\begin{equation}
\begin{aligned}
    \mathcal{L}(\theta)
      =\mathbb{E}_{\mathcal{D}_{\mathrm{teach}}}
      \bigl[&\ell_{\mathrm{traj}}(\hat{\mathbf{y}}_\theta(\tilde{x}),\mathbf{y})\\
            &-\lambda\log p_\theta(c\mid\tilde{x})\bigr],
\end{aligned}
    \label{eq:distillation}
\end{equation}
where the expectation is over demonstration tuples, $\ell_{\mathrm{traj}}$ is the student's trajectory loss, and $\lambda\geq0$ weights language supervision.
For a student without a language output, the second term is omitted.
At deployment, the student predicts directly from its inputs without the discovery loop or the teacher model.
The simulator, model choices, and training settings are specified in Sec.~\ref{sec:implementation}.

%% file: sec/4_implementation.tex
\section{Implementation Details}
\label{sec:implementation}

The \emph{harness} connects $\pi_{\mathcal K}$ to a fixed simulator through observation, driving, and evaluation interfaces.
It permits current observations, history, and declared auxiliary inputs, but prohibits future states, ground-truth actor states, global ego poses, and scene-file access.
We describe the driving harness, including scenario sets, scoring, and failure feedback (Sec.~\ref{sec:harness}), policy execution (Sec.~\ref{sec:policy-execution}), and trajectory collection for student training (Sec.~\ref{sec:trajectory-collection}).

\subsection{Driving Harness}
\label{sec:harness}
\label{sec:problem-setting}
\label{sec:evaluation}

\paragraph{Scenario sets.}
We instantiate $\operatorname{Rollout}(\pi_{\mathcal K},z)$ in HUGSIM~\cite{hugsim} and AlpaSim~\cite{alpasim}, denoted by $\mathrm H$ and $\mathrm A$, respectively.
For each simulator $e\in\{\mathrm H,\mathrm A\}$, the scenario sets $\mathcal Z_{\mathrm{dev}}^e$ and $\mathcal Z_{\mathrm{test}}^e$ instantiate the method's development and test sets, with disjoint source scenes:
\begin{equation}
\begin{aligned}
    |\mathcal Z_{\mathrm{dev}}^{\mathrm H}|&=265,
    &|\mathcal Z_{\mathrm{test}}^{\mathrm H}|&=155,\\
    |\mathcal Z_{\mathrm{dev}}^{\mathrm A}|&=100,
    &|\mathcal Z_{\mathrm{test}}^{\mathrm A}|&=441.
\end{aligned}
\label{eq:implementation-scenario-sets}
\end{equation}

HUGSIM is composed of 420 usable scenarios, each of which is a different situation taking place in one of 81 underlying scenes.
The development set $\mathcal Z_{\mathrm{dev}}^{\mathrm H}$ contains all of nuScenes, and $\sim$80\% of Waymo and KITTI-360, and $\mathcal Z_{\mathrm{test}}^{\mathrm H}$ contains the remaining $\sim$20\% of Waymo and KITTI-360, and the entirety of PandaSet.
AlpaSim uses NuRec scenes~\cite{NVIDIA2025HF} and replays logged traffic.
Similar to HUGSIM, the simulator includes reactive traffic agents, however their present implementation is insufficiently stable for use in this study.
AlpaSim's 441-scene validation pool is disjoint from development; $\mathcal Z_{\mathrm{test}}^{\mathrm A}$ is this full pool, reported in Table~\ref{tab:alpasim_main_results}.

\paragraph{Scores.}
HUGSIM rollouts are evaluated with the \textit{closed-loop} HD-Score~\cite{terratransfer++}:
\begin{equation}
    q(\tau)=\frac{R_C}{M}\sum_{m=1}^{M}
    \mathrm{NC}_m\,\mathrm{DAC}_m\,
    \frac{5\,\mathrm{TTC}_m+2\,\mathrm{COM}_m}{7}.
    \label{eq:implementation-score}
\end{equation}
Here $R_C$ is route completion and $M\geq1$ counts keyframes at 0.5\,s intervals; NC, DAC, TTC, and COM denote no \mbox{at-fault} collision, drivable-area compliance, time to collision, and comfort. 
Unlike the \textit{native} default HD-Score included in HUGSIM, the closed-loop HD-Score (CL-HD) evaluates the trajectory which is executed by the model, rather than its predicted trajectory at every timestep.

AlpaSim rollouts are evaluated using the default scene score.

\paragraph{Failure feedback.}
For each failure in $\mathcal F_r$, the report $\sigma_r(z)$ exposes frames, action traces, scores, and the termination class to the discovery agents.
These reports guide target-scenario selection; paired evaluations on $\mathcal Z_h=\mathcal Z_h^{\mathrm{tgt}}\cup\mathcal Z_h^{\mathrm{ctl}}$ record recovered scenarios $\mathcal Z_h^{+}$ and regressions $\mathcal Z_h^{-}$.
There are 6 types of episode termination cases (5 failure, 1 success): collision with a vehicle, collision with a non-vehicle object, off-route, stall (advance less than \SI{1}{m} in \si{15}{s}), reaching the step limit (\si{100}{s}), and route completion.

\subsection{Policy Execution}
\label{sec:policy-execution}
We instantiate $\pi_{\mathcal K}$ with Claude Opus 5.5.
The harness collects and validates the 3-second plan $\mathbf u_t$ predicted by $\pi_{\mathcal K}$ from $x_t$ and passes it to the simulator's controller.
If validation rejects an answer, the harness asks once more and states the reason for the rejection; it repairs invalid fields in the second answer and, if no usable plan results, the ego slows along its current heading. In practice, the answer syntax was always valid.
The simulator's controller (iLQR in HUGSIM, nonlinear MPC in AlpaSim) executes the first step of $\mathbf u_t$, and then replans at the next step $t+1$. 
HUGSIM runs at 4 Hz and AlpaSim runs at 2 Hz. In both, $\mathbf u_t$ is of duration \SI{3}{s}, with \SI{0.5}{s} waypoint spacing.

\subsection{Trajectory Collection and Student Training}
\label{sec:trajectory-collection}

We collect teacher rollout trajectories $\tau_{\mathcal K_\star}(z)$ on scenarios $z\in\mathcal Z_{\mathrm{teach}}^{e}$, with $e\in\{\mathrm H,\mathrm A\}$.
For HUGSIM, $\mathcal Z_{\mathrm{teach}}^{\mathrm H}=\mathcal Z_{\mathrm{dev}}^{\mathrm H}$: the teacher runs on each scenario three times in full, plus a rewind rollout $\tau^{\mathrm{rew}}_{\mathcal K_\star}(z)$ for each scenario that the teacher failed in all three previous runs.
For AlpaSim, $\mathcal Z_{\mathrm{teach}}^{\mathrm A}$ contains 600 scenarios from the curated train split (1,761 scenes): the 100 scenarios in $\mathcal Z^{\mathrm A}_{\mathrm{dev}}$ plus 500 randomly sampled ones.

These teacher rollouts $\tau_{\mathcal K_\star}(z)$ are then broken down into \SI{4}{s} executed trajectory segments $\mathbf y_t$, forming the corresponding segment datasets $\mathcal D_{\mathrm{teach}}^{e}$.
The final datasets are filtered by only including segments for which $\mathrm{DAC}=\mathrm{NC}=1$.
The student model's input $\tilde x_t$ includes raw camera frames, ego motion history, and the navigation command.

We used this data to fine-tune ReCogDrive~\cite{li2026recogdrive} (2B-parameter VLM only, no diffusion planner) using Eq.~\eqref{eq:distillation}, training for 1 epoch on $\mathcal D_{\mathrm{teach}}^{\mathrm H}$ and 3 epochs on $\mathcal D_{\mathrm{teach}}^{\mathrm A}$.
Results are presented in Tables~\ref{tab:hugsim_main} and~\ref{tab:alpasim_main_results}.

%% file: sec/5_experiments.tex
\section{Experiments}
\label{sec:experiments}

We first describe each skill in the final library and measure its contribution through a cumulative ablation on the HUGSIM test set (Sec.~\ref{sec:skill-ablations}). We then compare the teacher and the distilled student against baselines on HUGSIM and AlpaSim (Sec.~\ref{sec:teacher-student-performance}), and finally test whether the skill library transfers to other base LLMs (Sec.~\ref{sec:base-llm-transfer}).

\subsection{Skills}
\label{sec:skill-ablations}
\label{sec:final-harness}

\begin{table}[!tbp]
\centering
\small
\setlength{\tabcolsep}{4pt}
\begin{tabular}{@{}l ccc@{}}
\toprule
Skill & CL-HD $\uparrow$ & $R_C$ $\uparrow$ & Compl.\,\% $\uparrow$ \\
\midrule
Actions only & 27.9 & 30.8 & 15.8 \\
+ Overlay                    & 30.6 & 33.5 & 17.3 \\
+ Intermediate goal          & 33.0 & 35.9 & 21.6 \\
+ Memory                     & 34.6 & 37.1 & 23.6 \\
+ Pass stopped vehicle       & 39.2 & 42.0 & 27.5 \\
+ Reverse                    & 41.2 & 43.2 & 28.1 \\
+ Back-off maneuver          & 44.4 & 47.2 & 33.7 \\
+ Gap-width readout          & 47.0 & 50.2 & 37.5 \\
+ BEV on turns          & 49.3 & 52.6 & 42.1 \\
+ Path clearance check       & 54.7 & 57.2 & 47.6 \\
+ Rewind$^{\dagger}$         & \textbf{69.0} & \textbf{71.5} & \textbf{65.3} \\
\bottomrule
\end{tabular}
\caption{Cumulative ablation study of the DriveTutor harness' skills. The baseline is \textit{Actions only}: the driver only sees the raw front-camera image, the navigation command, its current speed, and steering. Each skill is then added successively and the new performance is presented. Evaluation is done on the held-out test set of HUGSIM in closed loop  
(PandaSet 112, KITTI-360 23, Waymo 20; see Sec.~\ref{sec:harness}). 
All values are the mean of the per-dataset scores (PandaSet, KITTI-360, Waymo), so each dataset is weighted equally, as in Table~\ref{tab:hugsim_main}.
$^{\dagger}$The harness with the full skill library $\mathcal{K}_\star$.
CL-HD is the closed-loop HD-Score, $R_C$ is the route completion, and Compl. is the share of runs that reach the end of the route, all $\times 100$. See Sec.~\ref{sec:skill-ablations} for details of all skills.
}
\label{tab:harness-ablation}
\end{table}

\begin{table*}[!htbp]
\centering
\small
\setlength{\tabcolsep}{3pt}
\begin{adjustbox}{max width=\textwidth}
\begin{tabular}{@{}l ccccc cccc cccc@{}}
\toprule
&
\multicolumn{5}{c}{Sub-metrics} & \multicolumn{4}{c}{HD-Score by difficulty} & \multicolumn{4}{c}{HD-Score by  dataset} \\
\cmidrule(lr){2-6}\cmidrule(lr){7-10}\cmidrule(l){11-14}
Method &
NC & DAC & TTC & COM & $R_C$ & Easy & Med. & Hard & Ext. & \makecell{Panda-\\Set} & \makecell{KITTI-\\360} & Waymo & All$^*$\\ %
& & & & & & {\scriptsize $n{=}24$} & {\scriptsize $n{=}46$} & {\scriptsize $n{=}39$} & {\scriptsize $n{=}46$} & {\scriptsize $n{=}112$} & {\scriptsize $n{=}23$} & {\scriptsize $n{=}20$} & \\
\midrule
\multicolumn{14}{@{}l}{\textit{End-to-end baselines}} \\
UniAD \cite{uniad}           &
92.9 & 98.7 & 88.2 & 96.5 & 40.0 & 75.2 & 55.8 & \underline{21.2} & 13.1 & \underline{40.4} & 15.7 & 45.2 & 33.8 \\
VAD  \cite{vad}              &
89.4 & 98.2 & 81.5 & 79.9 & 28.4 & 62.8 & 17.8 & 16.4 & 14.3 & 27.4 & 11.5 & 14.5 & 17.8 \\
LTF \cite{ltf}               &
90.9 & 98.5 & 84.4 & 79.5 & 36.5 & 77.3 & 22.5 & 16.0 & \underline{30.0} & 34.9 & 16.6 & 30.2 & 27.2 \\
DrivoR \cite{drivor}         &
92.9 & \underline{99.0} & 86.8 & 68.6 & \underline{45.7} & \underline{84.3} & 41.1 & 16.2 & \textbf{33.2} & 40.0 & 32.2 & 42.5 & 38.2 \\
Gigapixel \cite{gigapixel}   &
\underline{95.6} & \textbf{99.1} & 92.3 & 79.8 & 42.6 & 75.0 & 51.8 & 16.7 & 23.8 & 38.8 & 34.0 & 40.2 & 37.7 \\
ReCogDrive-VLM-2B &
90.8 & 98.3 & 84.9 & 71.2 & 37.0 & 82.1 & 24.0 & 17.2 & 24.1 & 34.1 & 23.3 & 24.9 & 27.4 \\
\midrule
\multicolumn{14}{@{}l}{\textit{ReCogDrive fine-tuned, labels from:}} \\
\quad Re-rendered logged ego$^\S$ &
94.9 & 97.6 & 91.4 & 96.8 & 23.6 & 46.4 & 19.2 & 13.7 & 19.3 & 24.9 & 9.7 & 20.1 & 18.2 \\
 \quad DriveTutor rollouts (w/o reasoning) &
\underline{95.6} & 98.7 & \underline{92.5} & \textbf{99.4} & 42.1 & 82.8 & \underline{62.9} & 11.5 & 20.9 & 40.3 & \underline{34.8} & \underline{48.6} & \underline{41.2} \\
\quad DriveTutor rollouts (w/ reasoning) &
\textbf{96.5} & 98.7 & \textbf{94.1} & \underline{98.2} & \textbf{53.6} & \textbf{92.1} & \textbf{77.4} & \textbf{30.9} & 23.9 & \textbf{52.8} & \textbf{48.7} & \textbf{52.2} & \textbf{51.2} \\

\midrule
\multicolumn{14}{@{}l}{\refrow{\textit{Teacher}}} \\
\refrow{Actions only (no skills)} &
\refrow{92.3} & \refrow{99.3} & \refrow{88.6} & \refrow{91.2} & \refrow{33.6} & \refrow{70.5} & \refrow{43.8} & \refrow{9.3} & \refrow{16.5} & \refrow{33.9} & \refrow{12.8} & \refrow{37.0} & \refrow{27.9}
\\
\refrow{DriveTutor w/o rewind (ours)} &
\refrow{93.9} & \refrow{99.1} & \refrow{91.1} & \refrow{97.3} & \refrow{55.6} & \refrow{94.6} & \refrow{92.4} & \refrow{32.0} & \refrow{11.5} & \refrow{52.7} & \refrow{54.7} & \refrow{56.6} & \refrow{54.7} \\
\refrow{DriveTutor (ours)} &
\refrow{95.3} & \refrow{99.4} & \refrow{92.9} & \refrow{96.8} & \refrow{69.4} & \refrow{98.7} & \refrow{96.0} & \refrow{52.2} & \refrow{35.2} & \refrow{66.4} & \refrow{62.6} & \refrow{78.0} & \refrow{69.0} \\
\bottomrule

\end{tabular}
\end{adjustbox}
\caption{\textbf{Closed-loop results on the held-out HUGSIM test set}
(155 scenarios: PandaSet 112, KITTI-360 23, Waymo 20; nuScenes is entirely in the development set).
The HD-Score is the closed-loop HD-Score, which scores the executed rollout \cite{terratransfer++}.
Middle block: the student ReCogDrive model fine-tuned on DriveTutor rollouts in HUGSIM.
$^*$Mean of the per-dataset scores, so each dataset is weighted equally. $^\S$Behavior cloning of the logged ego trajectory, only on the
$k{=}57$ train scenarios that log replay completes without collision.
\textbf{Bold}/\underline{underline}: best/second best, excluding the teacher rows.}
\label{tab:hugsim_main}
\end{table*}

\begin{figure*}[!htbp]
\centering
\includegraphics[width=\linewidth]{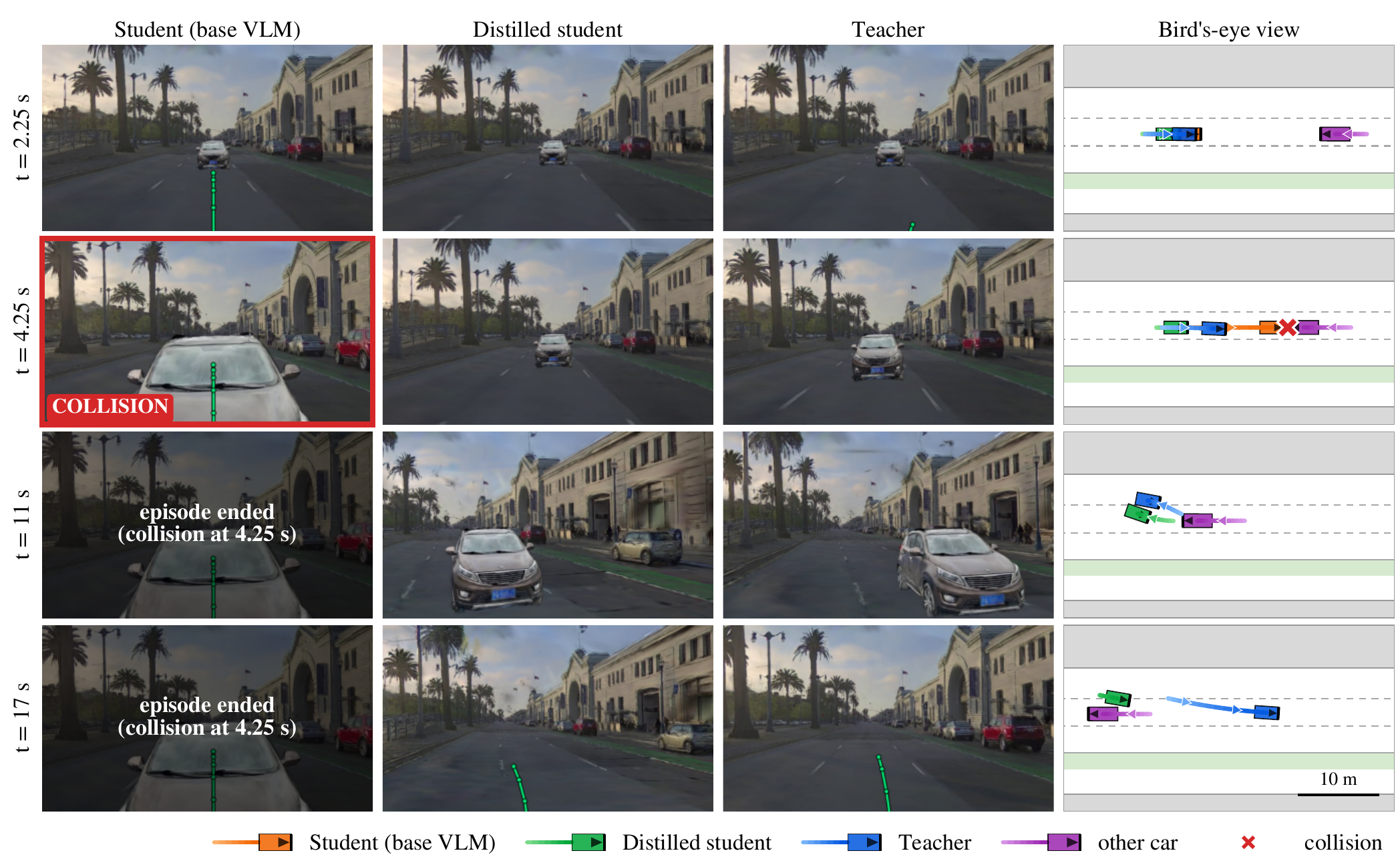}
\caption{%
\textbf{Car oncoming in the ego lane (HUGSIM, PandaSet, hard).}
Closed-loop rollouts of the base model, distilled student, and teacher; time advances from top to bottom.
The last column is a bird's-eye view (BEV) of the same moment, with each vehicle's executed path over the preceding 3\,s drawn in its own color from light to dark.
The fine-tuned student avoids an oncoming vehicle in the ego lane by executing a maneuver similar to the discovered skill ``\textit{back-off maneuver}''.
}
\label{fig:qualitative}
\end{figure*}

\begin{figure*}[!htbp]
\centering
\includegraphics[width=\linewidth]{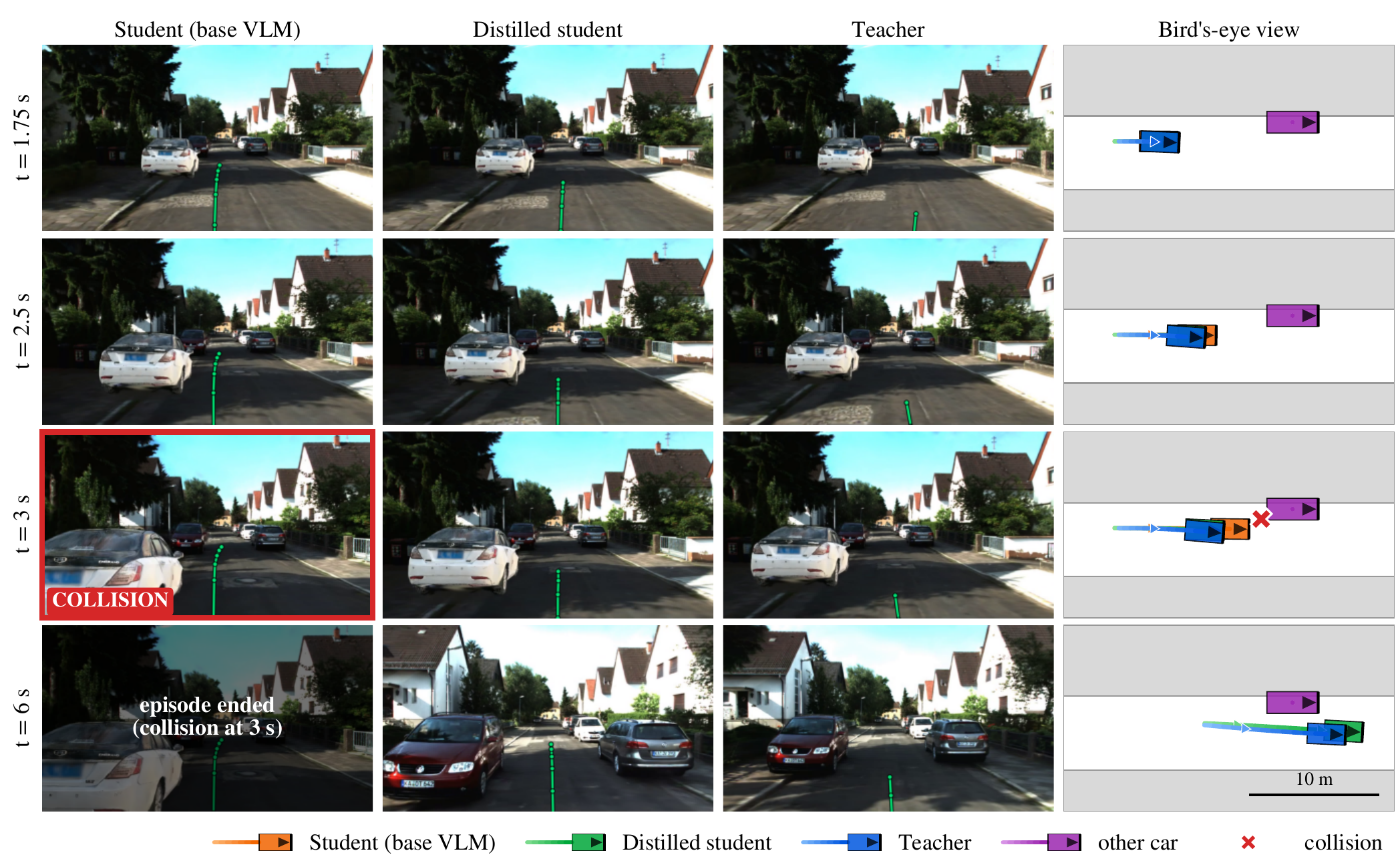}
\caption{%
\textbf{Parked car half-blocking the lane (HUGSIM, KITTI-360, medium).}
Layout as in Figure~\ref{fig:qualitative}.
The student model illustrates its ability to provide sufficient clearance for vehicles parked on either side of the road.
}
\label{fig:qualitative-parked}
\end{figure*}

\begin{table}[!htbp]
\centering
\footnotesize
\setlength{\tabcolsep}{3pt}
\begin{adjustbox}{max width=\linewidth}
\begin{tabular}{@{}l cc cccc@{}}
\toprule
& \multicolumn{2}{c}{Challenge metrics} & \multicolumn{4}{c}{Sub-metrics} \\
\cmidrule(lr){2-3}\cmidrule(l){4-7}
Method & Scene & km / & Coll. at-fault & Off-road & Corridor & Progress \\
       & score (\%) $\uparrow$ & inf. $\uparrow$ & (\%) $\downarrow$ & (\%) $\downarrow$ & (\%) $\downarrow$ & (\%) $\uparrow$ \\
\midrule
AutoVLA~\cite{autovla} & 27.3 & 0.14 & 12.2 & 31.1 & 19.7 & 38.5 \\
Alpamayo 1.5~\cite{nvidia2025alpamayo} & 57.2 & \textbf{1.02} & \textbf{4.5} & 10.7 & 24.0 & \textbf{76.7} \\
Alpamayo 2 Super~\cite{nvidia2025alpamayo} & 54.1 & \underline{0.87} & \underline{4.8} & 11.8 & 25.6 & 72.9 \\
ReCogDrive-VLM-2B~\cite{li2026recogdrive} & 53.9 & 0.53 & 9.5 & 15.0 & 17.5 & 66.9 \\
\midrule
\multicolumn{7}{@{}l}{\textit{ReCogDrive fine-tuned, labels from:}} \\
\quad Re-rendered logged ego & 60.2 & 0.78 & 8.8 & 12.2 & \textbf{11.9} & 73.4 \\
\quad DriveTutor rollouts (w/o reasoning) & \underline{60.8} & 0.76 & 10.9 & \textbf{8.2} & 12.6 & 72.8 \\
\quad DriveTutor rollouts (w/ reasoning) & \textbf{63.6} & 0.84 & 9.0 & \underline{8.4} & \underline{12.5} & \underline{73.9} \\
\midrule
\multicolumn{7}{@{}l}{\refrow{\textit{Teacher}}} \\
\refrow{DriveTutor w/o rewind (ours)} & \textcolor{gray}{68.3} & \textcolor{gray}{1.01} & \textcolor{gray}{10.7} & \textcolor{gray}{3.2} & \textcolor{gray}{10.9} & \textcolor{gray}{74.4} \\
\bottomrule
\end{tabular}
\end{adjustbox}
\caption{\textbf{Closed-loop results in AlpaSim} on 441 held-out NuRec scenes \cite{NVIDIA2025HF} (one rollout per scene; fine-tuned students: mean over three training seeds). Our teacher achieves the best overall score, suggesting good handling in nominal driving scenarios. Fine-tuning of the student model (ReCogDrive) outperforms the much larger Alpamayo models (10B and 34B parameters).
\textbf{Bold}/\underline{underline}: best/second best, excluding the teacher.
}
\label{tab:alpasim_main_results}
\end{table}

The DriveTutor harness has ten skills, described below.

\emph{Ground-plane overlay} takes distance markers, vehicle-width guides, and candidate goals from the ground plane, and projects them into the camera image supplied in the context $x_t$.
The teacher's drawn path is projected onto the ground plane and paired with predicted speeds to construct its waypoint sequence $\mathbf{u}_t$.

\emph{Intermediate goals} let the teacher specify a visible waypoint and arrival heading when the selected goal is not directly reachable.

\emph{Memory} augments $x_t$ with past images, notes, and lead-vehicle distances estimated from past observed pixel positions. This helps estimate ego motion that distinguishes stopped from moving vehicles.

\emph{Passing a vehicle} after being stopped behind it for at least \SI{2}{s} allows the teacher to select a side and speed along a shifted route, then to generate $\mathbf{u}_t$ to pull out, pass, and return to its lane.

\emph{Reverse} creates room to pull out by backing up a teacher-selected distance after inspecting the rear view.

For a fast-approaching vehicle, \emph{back-off} uses the distance trend to trigger an evasive \textit{S}-shaped reverse and turn maneuver, putting the ego vehicle in the lane to its side and allowing the other to pass.

\emph{Gap-width readout} uses depth and semantics to compare gaps beside obstacles with vehicle width plus a margin, keeping clearance feedback once an obstacle leaves view.

\emph{BEV on turns} lets the teacher draw a path from the ego center in a reconstructed bird's-eye-view using homographic reprojection of the left, front, and right cameras.

The \emph{path clearance check} shifts planned trajectories away from obstacles it could otherwise hit, and reduces speed if the gaps around obstacles are still too narrow, planning ahead for a potential future opening.

\emph{Rewind} is a skill which makes use of the foundation model's understanding to address failures in challenging scenarios. During execution, snapshots are taken of the simulator state every second. In a failure case, it restores an earlier snapshot, supplies the teacher with previous paths and contact feedback, and retains the attempt with greatest progress. 
Rewind is a retry procedure that acts around the episode loop rather than directly on the execution of the harness in the simulator.
At the first backtracking step, it restores a snapshot at least \SI{5}{s} and \SI{10}{m} back. This is done to avoid restoring to a stalled scenario. Subsequent backtracks restore in increments of \SI{5}{s}. The teacher is given 2 attempts to get past its previous failure point, measured by route completion $R_C$, before backtracking to an earlier snapshot.

\paragraph{Cumulative ablation.}
Table~\ref{tab:harness-ablation} evaluates successive additions to $\mathcal K$ with Claude Opus 5.5 on 155 held-out HUGSIM test scenarios. We observe that each new skill generally improves average performance across all metrics.
The largest single-step CL-HD gains come from the path clearance check ($+5.4$ CL-HD, $+5.5$ completion), the stopped-vehicle pass ($+4.6$, $+3.9$) and the back-off maneuver ($+3.2$, $+5.6$).
Empirically, the gap-width readout skill is observed to have the effect of avoiding stalling failures and off-road due to better judgment of space available for driving in narrow road sections. Most other skills are found to mainly address collisions. 
Rewind, which lets the agent retry failed runs from earlier snapshots, adds a further $17.7$ points to completion rate, on top of the remainder of the harness' skill set.
Overall, the skills in $\mathcal K$ lead to a $2.5\times$ increase in closed-loop HD-Score, and a $4.1\times$ increase in completion rate.
Completion rate grows more quickly than $R_C$, indicating that the skills enable the driver to reach the final goal of runs that previously failed partway through. While the underlying world knowledge provided by the foundation model translates into some reasonable behavior out of the box, the discovered skills channel that knowledge into effective closed-loop driving.

\subsection{Teacher and Student Performance}
\label{sec:teacher-student-performance}
Tables~\ref{tab:hugsim_main} and~\ref{tab:alpasim_main_results} give results for our teacher and distilled student on HUGSIM and AlpaSim, respectively. 

\paragraph{Teacher.}
Our harnessed teacher achieves the highest scores on both benchmarks (69.0 HD-Score on HUGSIM and 68.3 scene score on AlpaSim) relative to the baselines. These results support its use as a teacher model for improving driving performance of a student model in both nominal and long-tail driving scenarios captured in the two benchmarks. 
 On AlpaSim, our teacher also outperforms Alpamayo~2~Super~\cite{nvidia2025alpamayo} (68.3 vs.\ 54.1), a 34B-parameter driving VLA trained specifically as a distillation teacher.
  We attribute this gap, at least in part, to the broader world knowledge and reasoning that a general frontier model acquires from adjacent tasks.
  Consistent with this, Claude Opus 5.5 scores 84.6 when we run the driving question-answering benchmark LingoQA~\cite{marcu2024lingoqa}, versus 79.2 reported for Alpamayo~2~Super.
Our experiments show that, given an appropriate harness, these capabilities extend beyond reasoning to the driving actions themselves. Although AlpaSim provides expert demonstrations in the form of human driving logs, these logs are non-reactive, \ie, they cannot supply corrective actions once the policy deviates from the recorded trajectory. As a result, they cannot support on-policy distillation or closed-loop fine-tuning of a student model. We leave it to future work to use our teacher in such settings. On HUGSIM, our teacher achieves the highest score at every difficulty level, notably on hard scenarios. On the train split, it solves 43 of the 56 hard scenarios; rollouts which can be used for distillation downstream.

\paragraph{Student.}
Distilling our teacher model into the VLM student allows it to outperform its base model on both HUGSIM HD-Score and AlpaSim scene score.
The student model, trained on $\mathcal D_{\mathrm{teach}}^{\mathrm H}$, 
improves its closed-loop HD-Score from 27.4 to 51.2. Improvements are observed across the 3 datasets, including the held-out PandaSet, and across easy, medium, and hard difficulties. %
Adding reasoning labels further benefits the student, improving its HD-Score by 10.0 points (41.2 $\to$ 51.2) when trained on decision-time reasoning traces. Figures~\ref{fig:qualitative} and~\ref{fig:qualitative-parked} show two representative behaviors learned by the student. In Figure~\ref{fig:qualitative}, it backs off from an oncoming vehicle driving head-on in the ego lane, a maneuver it acquired from teacher demonstrations of the discovered \textit{back-off maneuver} skill. In Figure~\ref{fig:qualitative-parked}, it navigates around parked cars that partially block its lane.

Table~\ref{tab:alpasim_main_results} shows the fine-tuned student also improving its AlpaSim scene score by 18\% (53.9 → 63.6) and outperforming the model fine-tuned on logged human driving (63.6 vs.\ 60.2). The distilled model with reasoning traces makes improvements on all three types of infractions (collision at-fault, off-road and corridor).

\subsection{Transfer to Other Base LLMs}
\label{sec:base-llm-transfer}
\begin{table}[!htbp]
\centering
\small
\setlength{\tabcolsep}{2.5pt}
\begin{tabular}{@{}l cc cc c@{}}
\toprule
& \multicolumn{2}{c}{Actions only} & \multicolumn{2}{c}{With skills} & \\
\cmidrule(lr){2-3}\cmidrule(lr){4-5}
Base LLM & CL-HD & Compl. & CL-HD & Compl. & $\Delta$CL-HD \\
\midrule
Claude Opus 5.5   & 27.9 & 19.4 & \textbf{54.7} & 46.9 & +26.8 \\
Claude Sonnet 5.5 & 27.4 & 16.8 & 54.5 & \textbf{49.0} & +27.1 \\
GPT Sol           & 28.8 & 21.9 & 46.9 & 39.4 & +18.1 \\
Qwen3.8-27B       & 24.8 & 19.4 & 42.1 & 36.8 & +17.3 \\
\bottomrule
\end{tabular}
\caption{Transfer of the skill library to other base LLMs on the 155 held-out HUGSIM test scenarios.
The harness, prompts, and skill library are fixed; only the base LLM changes.
\textit{With skills} uses the final library without rewind.
CL-HD is the mean of the per-dataset closed-loop HD-Scores, as in Table~\ref{tab:harness-ablation}; Compl.\ is the share of all 155 scenarios that reach the end of the route.
The Opus row with skills is the mean of three runs; every other row is one run.}
\label{tab:base-llm-transfer}
\end{table}

Skills discovered with Claude Opus also improve other base LLMs, including an open-weight model (Table~\ref{tab:base-llm-transfer}).
We keep the harness, prompts, skill library and 155 test scenarios fixed, and run each model with actions only (the first row of Table~\ref{tab:harness-ablation}), which measures the strength of the base model itself, and with the final skill library without rewind, which measures the gain from the skills.
We test three closed-weight LLMs: Claude Opus~5.5, Claude Sonnet~5.5~\cite{anthropic2026opus55}, and GPT Sol~\cite{openai2026gptsol}, and one open-weight model, Qwen3.8-27B~\cite{qwen38}.
The open-weight model tests whether the gains rely on the strength of large proprietary models, and gives a baseline anyone can rerun locally with fixed weights.
It runs at full precision on one NVIDIA A100 80\,GB GPU with vLLM on the simulator's machine, with thinking disabled (thinking raised the time per step from 15\,s to 160--270\,s).

Without skills, the four models perform similarly (CL-HD 24.8--28.8, completion 16.8--21.9\%).
Skills raise CL-HD by about 27 points for the Claude models (26.8 for Opus, 27.1 for Sonnet) and by 17--18 points for the others (18.1 for GPT Sol, 17.3 for Qwen3.8-27B), and completion by 17.4--32.2 points.
The observed gains across all base models exceed the run-to-run variability of the Opus harness (0.3 CL-HD points of standard deviation over three runs) by more than an order of magnitude.
With skills, Qwen3.8-27B reaches 42.1 CL-HD and 36.8\% completion, above every model without skills.
Since skill discovery was conducted with Claude Opus 5.5, the improvements on GPT Sol and Qwen3.8-27B demonstrate the transferability of the discovered skills without model-specific adaptation.

%% file: sec/6_conclusion.tex
\section{Conclusion}

We presented DriveTutor, a harness that turns a frontier model into a capable closed-loop driver through driving skills discovered from its own failures rather than being exclusively designed by hand.
On held-out HUGSIM scenarios, these skills raise Claude Opus 5.5 from 27.9 to 69.0 HD-Score and from 15.8\% to 65.3\% completion over an actions-only harness, and on AlpaSim the teacher outperforms Alpamayo~2~Super (68.3 vs.\ 54.1).
This suggests that frontier models already hold much of the knowledge needed for the driving long tail and mainly lack the tools to act on it.
The agent thus also serves as a scalable source of expert trajectories and decision-time reasoning.
Distilling these into a compact 2B-parameter VLA raises its HUGSIM HD-Score from 27.4 to 51.2, whereas behavior cloning of logged human driving reaches only 18.2; on HUGSIM, reasoning traces account for 10.0 points of this gain.

\paragraph{Limitations.}
Skill discovery still relies on human approval of experiments, and the teacher is too costly to run onboard, restricting it to offline data generation. Some skills, notably rewind, exploit simulator resets with no real-world counterpart, so they make the teacher a stronger demonstrator but not a deployable driver. Our results are also bounded by the fidelity of neural simulators, and our AlpaSim evaluation uses non-reactive traffic.

\paragraph{Future work.}
The student currently learns only from states the teacher visits; letting the teacher label the student's own states would enable DAgger-style on-policy distillation.
Pairing DriveTutor with adversarial scenario generators would let one system propose failures, the teacher resolve them, and the student learn from the resulting demonstrations.
Other directions include replacing human approval of experiments with an automated acceptance rule, and testing whether the student's reasoning faithfully reflects its decisions.